\documentclass[letterpaper]{article} 
\usepackage[preprint]{aaai2027}  
\usepackage[hyphens]{url}  
\usepackage{graphicx} 
\usepackage{natbib}  
\usepackage{caption} 
\usepackage{algorithm}
\usepackage{algorithmic}

\DeclareCaptionStyle{ruled}{labelfont=normalfont,labelsep=colon,strut=off} 

\usepackage{booktabs}

\usepackage{amsmath}
\usepackage{amssymb}
\usepackage{multirow}
\usepackage{colortbl}
\usepackage{xcolor}

\title{Variance-Aware Sequence Policy Optimization}

\author{
    Fangxun Shu\textsuperscript{\rm 1}\equalcontrib, Yue Liao\textsuperscript{\rm 3}\equalcontrib, Lei Zhang\textsuperscript{\rm 2}\equalcontrib, Yongjie Ye\textsuperscript{\rm 1}\equalcontrib, Haiyang Guo\textsuperscript{\rm 1},\\ Gengyuan Liu\textsuperscript{\rm 1}, Liang Xiao\textsuperscript{\rm 1}, Shuicheng Yan\textsuperscript{\rm 3}, Julian McAuley\textsuperscript{\rm 2}, Chao Feng\textsuperscript{\rm 1}\corresponding
}
\affiliations{
    \textsuperscript{\rm 1} ByteDance,
    \textsuperscript{\rm 2} University of California San Diego,
    \textsuperscript{\rm 3} National University of Singapore
}

\begin{document}

\maketitle

\begin{abstract}
Eliciting complex visual reasoning capabilities in VLMs via Reinforcement Learning is uniquely challenging due to the extreme heterogeneity of multimodal prompts. Existing policy optimization algorithms such as DAPO and GSPO fundamentally rely on static mechanisms to constrain policy updates. We identify this as a critical \textit{Static Dilemma}: applying the exact same clipping range across all prompts completely ignores the drastic variations in task difficulty. Consequently, this rigid boundary truncates valuable exploration on complex tasks, while failing to suppress noisy updates on simpler ones. To address this, we propose Variance-Aware Sequence Policy Optimization (VA-SPO), a dynamic RL framework that replaces rigid constraints with a variance-aware, asymmetric clipping mechanism. Utilizing Policy Ratio Variance ($\sigma_r$) as a real-time confidence monitor, VA-SPO dynamically expands the upper clipping bound for positive advantages to secure rare, correct reasoning paths during high-variance exploration. Conversely, it strictly compresses the lower bound for negative advantages to rigidly filter out incorrect reasoning. Extensive experiments on Qwen3-VL models (2B and 8B) across challenging benchmarks (MathVision, MathVista, DynaMath, and WeMath) demonstrate that VA-SPO significantly outperforms standard static baselines, including DAPO and GSPO, establishing a new algorithmic paradigm for visual reasoning. Our code is publicly available at \url{https://github.com/shufangxun/vaspo}.
\end{abstract}

\section{Introduction}

Reinforcement Learning (RL) has fundamentally driven the alignment and reasoning capabilities of Large Language Models (LLMs)~\citep{ppo, instructgpt, gpto1, guo2025deepseek}. 
Building upon this success, the research frontier has expanded to Vision-Language Models (VLMs)~\citep{qwen2-vl, liu2023visual, gpt-4o, gemini, gemini25, sail-vl, zhang2026think} as these foundation models evolve from simple visual perception to complex multimodal reasoning~\citep{vlrethinker, wethink, vlaathinker, openvlthinker, orsta, lu2026packlightcarryonbuilding}. 
To stabilize policy updates, GRPO~\cite{guo2025deepseek} employs symmetric token-level ratio clipping. Subsequent approaches refine its mechanism along different dimensions. DAPO~\cite{dapo} introduces asymmetric token-level clipping, while GSPO~\cite{gspo} adopts sequence-level optimization to improve training stability. 

\begin{figure*}[t]
    \centering
    \includegraphics[width=1.0\textwidth]{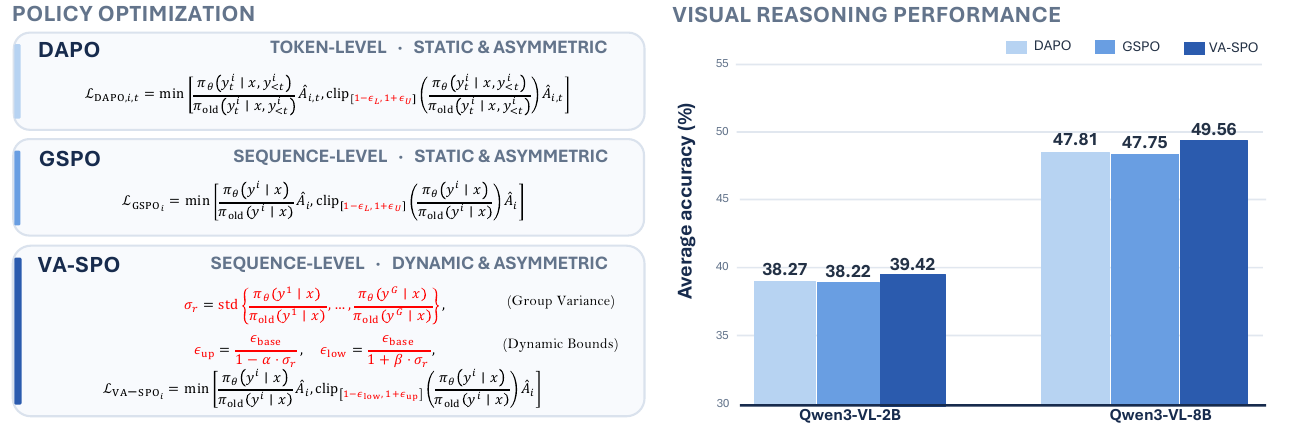}
    \caption{\textbf{Comparison of our proposed VA-SPO with DAPO and GSPO.} 
    \textbf{Left panels:} Theoretical formulations of loss functions. Unlike DAPO and GSPO which utilize static and asymmetric clipping, VA-SPO introduces variance-aware dynamic and asymmetric bounds ($\epsilon_{up}, \epsilon_{low}$) adjusted by group variance $\sigma_r$ to stabilize training. 
    \textbf{Right panels:} VA-SPO consistently achieves superior average accuracy over baselines across different model scales, demonstrating the effectiveness of the proposed dynamic clipping mechanism.}
    \label{fig:performance}
    \vspace{-1em}
\end{figure*}

However, all these existing paradigms suffer from a systemic limitation that we formalize as the \textit{Static Dilemma}: they fundamentally rely on a fixed, predefined clipping hyperparameter (\emph{e.g.}, $\epsilon$) across the entire training distribution. 
This ``one-size-fits-all'' constraint implicitly assumes a uniform distribution of prompt difficulty and sample variance, failing to accommodate the extreme heterogeneity of multimodal inputs. 
In complex visual reasoning, visual prompts exhibit vast differences in information density and reasoning depth. 
Consequently, a rigid boundary prematurely truncates valuable exploration signals on highly challenging tasks while failing to suppress optimization noise on simpler ones.

To address this dilemma, we propose Variance-Aware Sequence Policy Optimization (VA-SPO), a dynamic RL framework that replaces rigid constraints with an uncertainty-aware, asymmetric clipping mechanism. 

Rather than relying on fixed bounds, VA-SPO measures the dispersion of sequence-level policy ratio within each rollout group (Figure~\ref{fig:performance}, left).
This group-level statistic captures the heterogeneity of policy updates across responses to the same prompt. Specifically, VA-SPO dynamically expands the upper clipping range to retain positive-advantage learning signals, while tightening the lower clipping range to prevent excessive probability reduction for negative-advantage responses.
Conversely, it contracts the lower bound for negative advantages to filter out incorrect reasoning sequences and suppress optimization noise. 

We evaluate VA-SPO on Qwen3-VL~\citep{qwen3-vl} models at 2B and 8B parameter scales across six challenging visual reasoning benchmarks, including Dynamath~\citep{dynamath}, LogicVista~\citep{logicvista}, MathVision~\citep{mathvision}, MathVista~\citep{mathvista}, MathVerse~\citep{mathverse}, and WeMath~\citep{wemath}.
VA-SPO achieves higher average accuracy than DAPO~\cite{dapo} and GSPO~\cite{gspo} at both model scales (Figure~\ref{fig:performance}, right). Our empirical analyses further investigate the individual contributions of upper-bound expansion and lower-bound compression, highlighting the role of adaptive asymmetry in policy optimization.

In summary, our main contributions are three-fold:
\begin{itemize}
    \item We identify the Static Dilemma in vision-language model policy optimization, highlighting the limitation of applying uniform static bounds to highly heterogeneous multimodal reasoning tasks.
    \item We propose VA-SPO, a dynamic RL framework that utilizes a variance-driven, asymmetric clipping mechanism to modulate the trust region based on real-time model confidence.
    \item We demonstrate the effectiveness of VA-SPO across multiple model scales and visual reasoning benchmarks, and empirically revealing that dynamically expanding positive exploration while compressing negative noise is key to superior optimization.
\end{itemize}

\section{Related Work}

\paragraph{Reinforcement Learning for Reasoning.} 
Reinforcement
learning (RL) has become central to post-training VLMs~\citep{qwen2-vl, liu2023visual, gpt-4o, gemini, gemini25, sail-vl} and LLMs~\citep{gpto1, kimi_k2, guo2025deepseek, glm_4d5}. The evolution of RL algorithms for reasoning alignment has been driven by the fundamental trade-off between memory efficiency and variance reduction. Proximal Policy Optimization (PPO) \citep{ppo} has long served as the standard algorithm, utilizing a memory-intensive critic network to estimate baselines and reduce training variance. However, this actor-critic architecture is highly inefficient for large-scale language models. While dropping the critic drastically saves memory, it introduces severe policy gradient variance, destabilizing the optimization of complex logic. To resolve this, Group Relative Policy Optimization (GRPO) \citep{guo2025deepseek} emerged as the dominant evolutionary step. By standardizing rewards within a group of sampled rollouts for each prompt, GRPO constructs a dynamic mathematical baseline that effectively controls variance without requiring a separate value model. This elegant design eliminates critic overhead while fostering robust online exploratory reasoning.

\paragraph{Clipping Mechanisms in Policy Optimization.} 
While GRPO elegantly solves the baseline estimation problem, formulating trust region constraints to prevent destructive policy updates---a concept deeply rooted in classic policy gradient methods~\citep{trpo, ppo}---remains a critical challenge. GRPO~\citep{guo2025deepseek} employed a static, symmetric clipping boundary at the token level. Recognizing that positive and negative advantages drive learning differently, DAPO~\citep{dapo} advanced this by introducing token-level asymmetric clipping, applying a looser upper bound to encourage exploring correct paths and a stricter lower bound to penalize errors. Subsequently, GSPO~\citep{gspo} elevated optimization to the sequence level, although it surprisingly reverted to symmetric constraints. Despite this progressive trajectory, all these frameworks share a fatal flaw: they rely entirely on static bounds. This rigid paradigm ignores the extreme heterogeneity of multimodal tasks \citep{mathvista, mathvision}, where the model's confidence varies drastically depending on the prompt's difficulty.

\section{Method}

To overcome the limitations of static trust regions in heterogeneous visual reasoning tasks, we propose \textbf{Variance-Aware Sequence Policy Optimization (VA-SPO)}. Our framework dynamically adjusts asymmetric clipping bounds according to within-group policy ratio dispersion during policy optimization.

\subsection{Revisiting the Static Dilemma}
In standard policy optimization (e.g., GRPO, GSPO), the objective is to maximize the expected advantage $\hat{A}$ while constraining the policy update magnitude within a trust region. 
Following GSPO~\cite{gspo}, we define the length-normalized sequence-level likelihood ratio $s_{n,k}(\theta)$ for the $k$-th response $y_{n,k}$ 
to query $q_n$ as:
\begin{equation}
s_{n,k}(\theta) = \left( \frac{\pi_\theta(y_{n,k}|q_n)}{\pi_{\theta_{\text{old}}}(y_{n,k}|q_n)} \right)^{\frac{1}{|y_{n,k}|}}
\end{equation}

Conventional sequence-level policy optimization applies fixed clipping bounds to constrain the surrogate objective according the sign of the advantage $\hat{A}_{n,k}$:
\begin{itemize}
    \item \textbf{Positive Advantage ($\hat{A}_{n,k} > 0$)}: The objective is clipped when the sequence 
    ratio exceeds $1+\epsilon_{\mathrm{base}}$, 
    limiting further probability increases.
    \item \textbf{Negative Advantage ($\hat{A}_{n,k} \le 0$)}: The objective is clipped when the sequence 
    ratio falls below $1-\epsilon_{\mathrm{base}}$, 
    limiting further probability decreases.
\end{itemize}

\paragraph{The Static Dilemma.} Although treating positive and negative samples asymmetrically is theoretically sound, the reliance on a fixed $\epsilon_{\text{base}}$ ignores the drastic variations in model confidence across different prompts. Applying the same clipping range to both stable perception tasks and highly unstable reasoning tasks inevitably truncates valuable exploration signals on difficult samples while failing to suppress gradient noise from hallucinations in chaotic states.

\subsection{Variance-Aware Asymmetric Policy Optimization}
VA-SPO addresses the static dilemma by introducing a dynamic mechanism that evaluates sample-specific training value via policy divergence. The optimization proceeds in three stages:

\subsubsection{Stage 1: Measuring Group-Level Policy Ratio Dispersion.} 
To characterize the heterogeneity of policy updates within a rollout group, we compute the standard deviation of sequence-level likelihood ratios. For $K$ responses generated for query $q_n$, we define:
\begin{equation}
\begin{aligned}
\mu^{(n)} &= \frac{1}{K} \sum_{k=1}^K s_{n,k}(\theta), \\
\sigma_r^{(n)} &= \sqrt{\frac{1}{K} \sum_{k=1}^K \left( s_{n,k}(\theta) - \mu^{(n)} \right)^2}
\end{aligned}
\end{equation}
A large $\sigma_r^{(n)}$ indicates that the policy is in an unstable, highly divergent state, where the model lacks consensus on the reasoning path. Such samples represent high-value opportunities for corrective guidance. Conversely, a small $\sigma_r^{(n)}$ reflects a stable consensus, where aggressive updates are less necessary and may lead to overfitting.

\subsubsection{Stage 2: Adaptive Asymmetric Clipping.}
We utilize $\sigma_r^{(n)}$ to dynamically reshape the trust region. To capitalize on high-value exploration while maintaining stability, we define variance-driven dynamic bounds:

\begin{itemize}
    \item \textbf{Adaptive Expansion for Positive Exploration ($\hat{A}_{n,k} > 0$):} When the model discovers a correct reasoning path during a high-divergence state, we allow the policy to move more decisively toward this rare signal. We implement a variance-aware expansion of the upper bound:
    \begin{equation}
    \epsilon_{pos}^{(n)} = \frac{\epsilon_{\text{base}}}{1 - \alpha \cdot \sigma_r^{(n)}}
    \label{eq:pos}
    \end{equation}
    As $\sigma_r^{(n)}$ increases, $\epsilon_{pos}^{(n)}$ expands to ensure that high-value reasoning patterns are effectively captured.
    
    \item \textbf{Adaptive Compression for Negative Advantages ($\hat{A}_{n,k} \le 0$):} In high-divergence states, negative samples are often heavily contaminated by noise or hallucinations. To prevent these detrimental signals from destabilizing the policy, we strictly compress the lower bound:
    \begin{equation}
    \epsilon_{neg}^{(n)} = \frac{\epsilon_{\text{base}}}{1 + \beta \cdot \sigma_r^{(n)}}
    \label{eq:neg}
    \end{equation}
    As $\sigma_r^{(n)}$ increases, $\epsilon_{neg}^{(n)}$ shrinks toward zero, effectively filtering out noisy gradient updates and reducing the risk of policy collapse.
\end{itemize}

\subsubsection{Stage 3: Unified VA-SPO Objective.} 
By integrating these dynamic bounds, the final VA-SPO surrogate objective for the $n$-th query and $k$-th rollout is defined as:
\begin{equation}
\begin{aligned}
\ell_{n,k}(\theta)
=\min\Big[
& s_{n,k}(\theta)\hat{A}_{n,k},\\
& \operatorname{clip}\left(
s_{n,k}(\theta),
1-\epsilon_{\mathrm{neg}}^{(n)},
1+\epsilon_{\mathrm{pos}}^{(n)}
\right)\hat{A}_{n,k}
\Big].
\end{aligned}
\end{equation}
The overall objective is obtained by averaging 
the surrogate terms across $N$ queries and 
$K$ responses per query:
\begin{equation}
\mathcal{J}_{\mathrm{VA-SPO}}(\theta)
=
\frac{1}{NK}
\sum_{n=1}^{N}
\sum_{k=1}^{K}
\ell_{n,k}(\theta).
\end{equation}

This objective ensures that the trust region is adaptively wide for \textbf{positive exploration} and selectively narrow for \textbf{noise suppression}, automatically responding to the model's real-time confidence level.

\subsubsection{Design Rationale of the Hyperbolic Bounds.}
The hyperbolic form of Eq.~\eqref{eq:pos} and Eq.~\eqref{eq:neg} is chosen so that the two bounds respond to divergence in a complementary yet bounded manner, satisfying three properties a well-behaved dynamic trust region should have. First, at the low-variance limit $\sigma_r^{(n)}\!\to\!0$ both bounds collapse to the static baseline $\epsilon_{\text{base}}$, so VA-SPO strictly generalizes GSPO and recovers it whenever the model is already confident. Second, the derivatives $\partial\epsilon_{pos}^{(n)}/\partial\sigma_r^{(n)} = \alpha\epsilon_{\text{base}}(1-\alpha\sigma_r^{(n)})^{-2} > 0$ and $\partial\epsilon_{neg}^{(n)}/\partial\sigma_r^{(n)} = -\beta\epsilon_{\text{base}}(1+\beta\sigma_r^{(n)})^{-2} < 0$ confirm that the exploratory ceiling monotonically expands while the suppressive floor monotonically contracts as group disagreement grows, with magnitudes governed independently by $\alpha$ and $\beta$. Third, the negative bound is self-limiting: since $(1+\beta\sigma_r^{(n)})^{-1}\in(0,1]$, the floor can never invert the update sign or exceed the static bound, so noise suppression never destabilizes training. The positive bound instead admits a pole at $\sigma_r^{(n)}=1/\alpha$, which we avoid by capping the divergence used in Eq.~\eqref{eq:pos} at a safe fraction of this value. This asymmetry---a capped-but-aggressive ceiling paired with a naturally saturating floor---mirrors the learning signal, amplifying rare correct trajectories in high-divergence states while attenuating contaminated negative ones.

A natural concern is whether conditioning the bound on $\sigma_r^{(n)}$, itself a function of the policy ratio, creates a destabilizing feedback loop where a larger bound permits a larger update that inflates the next step's variance. Two mechanisms prevent this. First, the coupling is damped negative feedback: the negative floor contracts monotonically with $\sigma_r^{(n)}$ (Eq.~\eqref{eq:neg}), so any transient rise in divergence is met with \emph{stronger} suppression of the noisy updates that would amplify it. Second, $\sigma_r^{(n)}$ is computed per group from $K$ rollouts of a single prompt and re-estimated every step, tracking instantaneous disagreement rather than accumulating. Empirically (Figure \ref{fig:group_std}), the measured $\sigma_r$ stays bounded and stationary throughout training for both modalities---slowly rising without diverging---confirming the bound self-regulates rather than compounds.

To provide a clear and comprehensive overview of our method, we summarize the complete forward pass for computing the VA-SPO surrogate objective in Algorithm \ref{alg:vaspo}.

\begin{algorithm}[h!]
\caption{Variance-Aware Sequence Policy Optimization (VA-SPO)}
\label{alg:vaspo}
\begin{algorithmic}[1]
\REQUIRE Sequence ratios $\{s_{n,k}\}$ and Group-relative $\{A_{n,k}\}$ for $N$ queries and $K$ rollouts.
\REQUIRE Hyperparameters $\epsilon_{\text{base}}, \alpha, \beta$.
\ENSURE The VA-SPO surrogate objective $\mathcal{J}_{\text{VA-SPO}}$ to be maximized.

\STATE \textbf{Initialize} $\mathcal{J}_{\text{total}} \gets 0$
\FOR{$n = 1$ \TO $N$}
    \STATE \textbf{// 1. Compute Group-Level Policy Ratio Dispersion.}
    \STATE $\mu^{(n)} \gets \frac{1}{K} \sum_{k=1}^K s_{n,k}$
    \STATE $\sigma_r^{(n)} \gets \sqrt{\frac{1}{K} \sum_{k=1}^K (s_{n,k} - \mu^{(n)})^2}$
    
    \STATE \textbf{// 2. Compute Dynamic Hyperbolic Bounds.}
    \STATE $\epsilon_{\text{pos}}^{(n)} \gets \frac{\epsilon_{\text{base}}}{1 - \alpha \cdot \sigma_r^{(n)}}$
    \STATE $\epsilon_{\text{neg}}^{(n)} \gets \frac{\epsilon_{\text{base}}}{1 + \beta \cdot \sigma_r^{(n)}}$
    
    \STATE \textbf{// 3. Apply Asymmetric Clipping and Compute Objective}
    \FOR{$k = 1$ \TO $K$}
        \IF{$A_{n,k} > 0$}
            \STATE $s'_{n,k} \gets \min\left(s_{n,k}, 1 + \epsilon_{\text{pos}}^{(n)}\right)$ 
        \ELSE
            \STATE $s'_{n,k} \gets \max\left(s_{n,k}, 1 - \epsilon_{\text{neg}}^{(n)}\right)$ 
        \ENDIF
        
        \STATE \textbf{// Compute the standard clipped surrogate term}
        \STATE $\text{\(\ell_{n,k}\)} \gets \min\left( s_{n,k} A_{n,k}, \; s'_{n,k} A_{n,k} \right)$
        \STATE $\mathcal{J}_{\text{total}} \gets \mathcal{J}_{\text{total}} + \text{Surrogate}_{n,k}$
    \ENDFOR
\ENDFOR

\RETURN $\mathcal{J}_{\text{VA-SPO}} = \mathcal{J}_{\text{total}} / (N \cdot K)$
\end{algorithmic}
\end{algorithm}

\section{Experiments}

\subsection{Experimental Setup}

\subsubsection{Models and Baselines.} To demonstrate the scalability and generalization of VA-SPO, we evaluate our method on two state-of-the-art open-weight vision-language models: Qwen3-VL-2B and Qwen3-VL-8B \citep{qwen3-vl}. We select these foundational models because of their exceptionally strong initial multimodal capabilities, allowing us to rigorously isolate the reasoning improvements brought purely by RL alignment. We benchmark our approach against two strong paradigms:
\begin{itemize}
    \item \textbf{DAPO \citep{dapo}:} A representative token-level asymmetric RL baseline. To ensure a fair comparison, we implement DAPO with its optimal static asymmetric bounds, specifically utilizing a wide clipping range of $[0.80, 1.28]$.
    \item \textbf{GSPO \citep{gspo}:} The state-of-the-art sequence-level RL baseline. We strictly follow its original implementation by applying an extremely tight, symmetric static constraint of $[0.9997,1.0004]$.
\end{itemize}

\subsubsection{Evaluation Benchmarks.} We employ the standardized VLMEvalKit \citep{vlmevalkit} to ensure reproducible and unbiased evaluation. We focus on extremely challenging multimodal mathematical and logical reasoning tasks, which naturally induce drastic variations in task difficulty and model confidence. Specifically, our evaluation suite encompasses DynaMath \citep{dynamath}, LogicVista \citep{logicvista}, MathVision \citep{mathvision}, MathVista \citep{mathvista}, MathVerse \citep{mathverse}, and WeMath \citep{wemath}.

\subsubsection{Implementation Details.} We optimize the models for three epochs using our proposed VA-SPO algorithm. The RL training is conducted on a 45K combined dataset filtered from Orsta~\citep{orsta} and ViRL~\citep{vlrethinker}, and is efficiently implemented within the VeRL~\citep{verl} framework. For the optimization process, we set the learning rate to 1e-6 and employ a global batch size of 256. To ensure robust advantage estimation and accurate policy ratio variance, we generate $K=8$ rollouts for each prompt. We set the dynamic sensitivity multipliers, $\alpha$ (for the positive upper bound) and $\beta$ (for the negative lower bound), as 5.

\begin{table*}[t]
\centering
\caption{\textbf{VA-SPO achieves the best overall accuracy on visual reasoning benchmarks at Qwen3-VL 2B and 8B model scales.} The best result in each benchmark column for each model scale is highlighted in bold.}
\label{tab:main_results}
\begin{tabular*}{\textwidth}{@{\extracolsep{\fill}}l|l|cccccc|c@{}}
\toprule
\multirow{2}{*}{\textbf{Model}} & \multirow{2}{*}{\textbf{Method}} & \multirow{2}{*}{\textbf{DynaMath}} & \multirow{2}{*}{\textbf{LogicVista}} & \multirow{2}{*}{\textbf{WeMath}} & \textbf{MathVerse} & \multirow{2}{*}{\textbf{MathVision}} & \textbf{MathVista} & \multirow{2}{*}{\textbf{Avg.}} \\
& & & & & \textbf{(Mini)} & & \textbf{(Mini)} & \\
\midrule
\multirow{5}{*}{Qwen3-VL-2B} 
& SFT & 8.18 & 37.14 & 34.00 & 33.38 & 17.32 & 50.90 & 30.15 \\
& GRPO & 19.16 & 41.28 & 42.58 & 46.98 & \textbf{20.34} & 57.30 & 37.94 \\
& DAPO & 17.56 & 43.18 & 40.57 & 48.35 & 18.59 & 61.40 & 38.28 \\
& GSPO & 18.96 & 42.95 & 42.67 & 45.81 & 18.12 & 60.80 & 38.22 \\
 & \textbf{VA-SPO} & \textbf{20.36} & \textbf{43.40} & \textbf{43.14} & \textbf{48.73} & 18.42 & \textbf{61.50} & \textbf{39.26} \\
\midrule
\multirow{5}{*}{Qwen3-VL-8B} 
& SFT & 17.17 & 39.37 & 49.05 & 34.77 & 24.21 & 65.30 & 38.31 \\
& GRPO & 17.23 & 43.85 & 59.24 & 62.31 & \textbf{30.63} & 69.70 & 47.16 \\
& DAPO & 14.85 & 44.50 & 59.50 & \textbf{65.80} & 30.40 & 71.81 & 47.81 \\
& GSPO & 15.97 & 43.85 & 60.67 & 64.47 & 29.97 & 71.60 & 47.75 \\
 & \textbf{VA-SPO} & \textbf{19.16} & \textbf{48.77} & \textbf{62.95} & 63.20 & 29.80 & \textbf{73.50} & \textbf{49.56} \\
\bottomrule
\end{tabular*}
\end{table*}

\begin{table*}[t]
\centering
\caption{\textbf{Jointly adapting positive and negative 
clipping bounds achieves the highest average accuracy on Qwen3-VL-2B, outperforming static clipping.} Static uses the fixed GSPO thresholds of $1+0.0004$ and $1-0.0003$, while Dynamic applies the proposed 
variance-aware adaptation.}
\label{tab:ablation_comp}
\begin{tabular*}{\textwidth}{@{\extracolsep{\fill}}ll | cccccc | c@{}}
\toprule
\multirow{2}{*}{\textbf{Pos.}} & \multirow{2}{*}{\textbf{Neg.}} & \multirow{2}{*}{\textbf{DynaMath}} & \multirow{2}{*}{\textbf{LogicVista}} & \multirow{2}{*}{\textbf{WeMath}} & \textbf{MathVerse} & \multirow{2}{*}{\textbf{MathVision}} & \textbf{MathVista} & \multirow{2}{*}{\textbf{Avg.}} \\
& & & & & \textbf{(Mini)} & & \textbf{(Mini)} & \\
\midrule
Static & Static & 18.96 & 42.95 & 42.67 & 45.81 & 18.12 & 60.80 & 38.22 \\
\midrule
Dynamic & Static & 17.76 & 42.28 & 42.67 & 45.81 & \textbf{19.21} & 58.70 & 37.74 \\
Static & Dynamic & 19.96 & \textbf{44.07} & 44.00 & 45.69 & 17.60 & 61.01 & 38.73 \\
\midrule
\textbf{Dynamic} & \textbf{Dynamic} & \textbf{20.36} & 43.40 & \textbf{43.14} & \textbf{48.73} & 18.42 & \textbf{61.50} & \textbf{39.26} \\
\bottomrule
\end{tabular*}
\vspace{-1em}
\end{table*}

\subsection{Main Results}
\noindent \textbf{Visual Reasoning Benchmark.}
The main quantitative results are summarized in Table \ref{tab:main_results}. Both DAPO ($[1-0.2, 1+0.28]$) and GSPO ($[1-0.0003, 1+0.0004]$) rely on \textbf{static} bounds; while these predefined margins improve over SFT, their ``one-size-fits-all'' nature is excessively rigid under the extreme heterogeneity of visual reasoning tasks.

In contrast, by dynamically managing real-time policy divergence, VA-SPO consistently achieves state-of-the-art average performance across both model scales. On the \textbf{Qwen3-VL-2B} scale, VA-SPO achieves an average accuracy of 39.42\%, outperforming the static GSPO (38.22\%) and DAPO (38.27\%) baselines by absolute margins of \textbf{+1.20\%} and \textbf{+1.15\%}, respectively. Notably, on benchmarks requiring highly dynamic logical derivations (e.g., DynaMath), our variance-aware clipping mechanism successfully prevents the premature truncation of rare correct reasoning paths, yielding robust performance leaps.

Crucially, we observe a positive scaling trend regarding our algorithmic gains. As the model capacity scales from 2B to 8B, VA-SPO reaches the highest average accuracy of 49.56\%, further expanding its absolute lead over GSPO (47.75\%) and DAPO (47.81\%) to \textbf{+1.81\%} and \textbf{+1.75\%}. This expanding margin validates our core hypothesis: as VLMs scale and tackle more complex reasoning, statically defined trust regions become severe bottlenecks, and addressing high policy variance dynamically is critical for unlocking their full potential.

We note that in this saturated regime---where strong RL variants such as DAPO and GSPO themselves improve over GRPO by only around one point on average---absolute margins are inherently compressed, as the averages span six benchmarks with limited headroom. What distinguishes VA-SPO is not a single large jump but the \emph{consistency} of its advantage: it leads the aggregate at both scales and across both modalities (Table~\ref{tab:language-main-result}), and the margin widens rather than shrinks as capacity grows. This monotonic scaling, rather than the raw magnitude on any one benchmark, is the effect we claim.

\begin{figure*}[t]
    \centering
    \includegraphics[width=\textwidth]{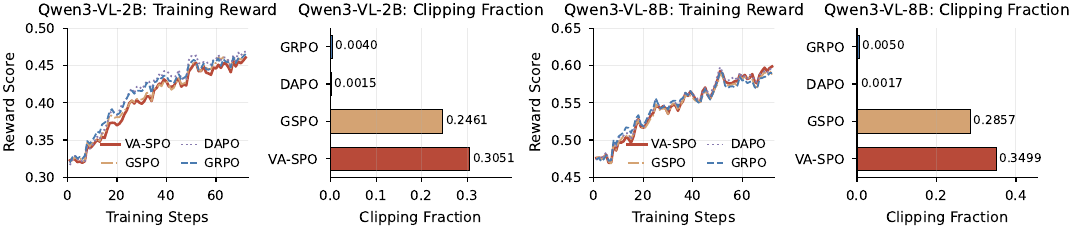}
    \caption{\textbf{VA-SPO achieves the highest average 
clipping fractions on Qwen3-VL-2B and 
Qwen3-VL-8B among the compared methods.} The reward panels 
show smoothed training reward curves, while the 
clipping panels report the average fraction of 
clipped samples over training steps.}
    \label{fig:clipping_fraction}
\end{figure*}

\begin{figure*}[t]
  \centering
  \begin{minipage}[t]{0.46\textwidth}
    \centering
    \includegraphics[width=\linewidth]{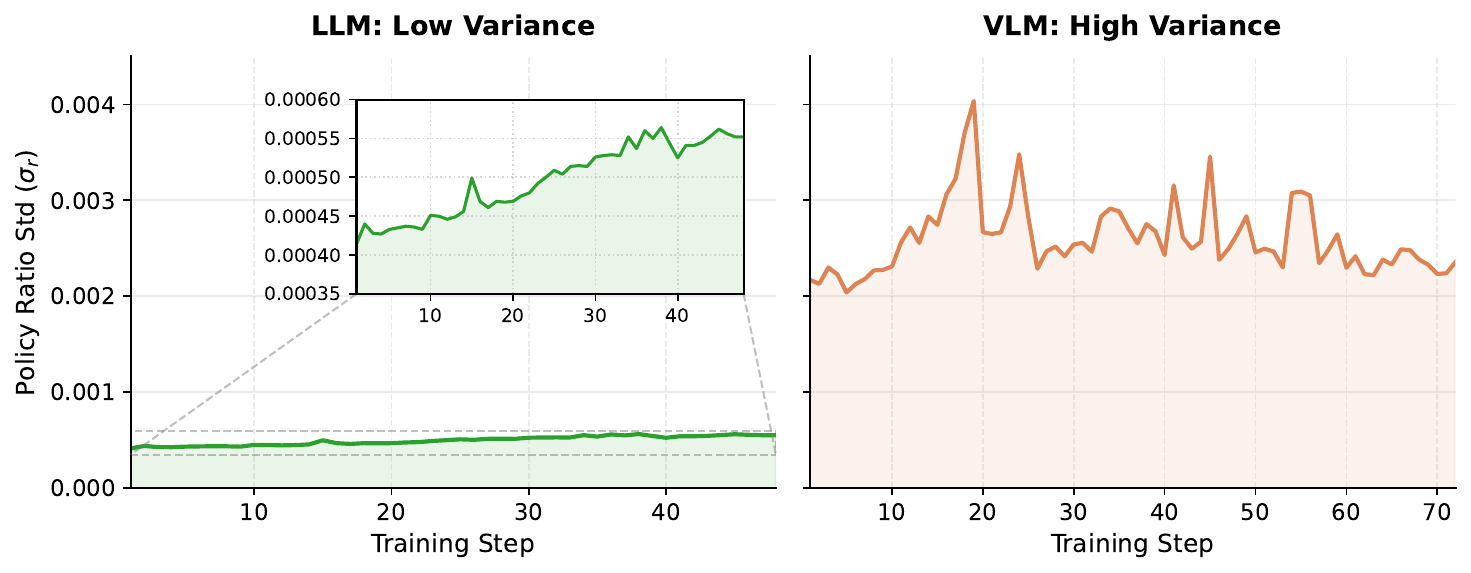}
    \caption{\textbf{Qwen3-VL-2B exhibits more pronounced 
policy-ratio dispersion than Qwen3-1.7B during 
training.} Evolution of the within-group standard deviation of sequence-level policy ratios for VLM and LLM.}
    \label{fig:group_std}
    \vspace{-1em}
  \end{minipage}\hfill
  \begin{minipage}[t]{0.51\textwidth}
    \centering
    \includegraphics[width=\linewidth]{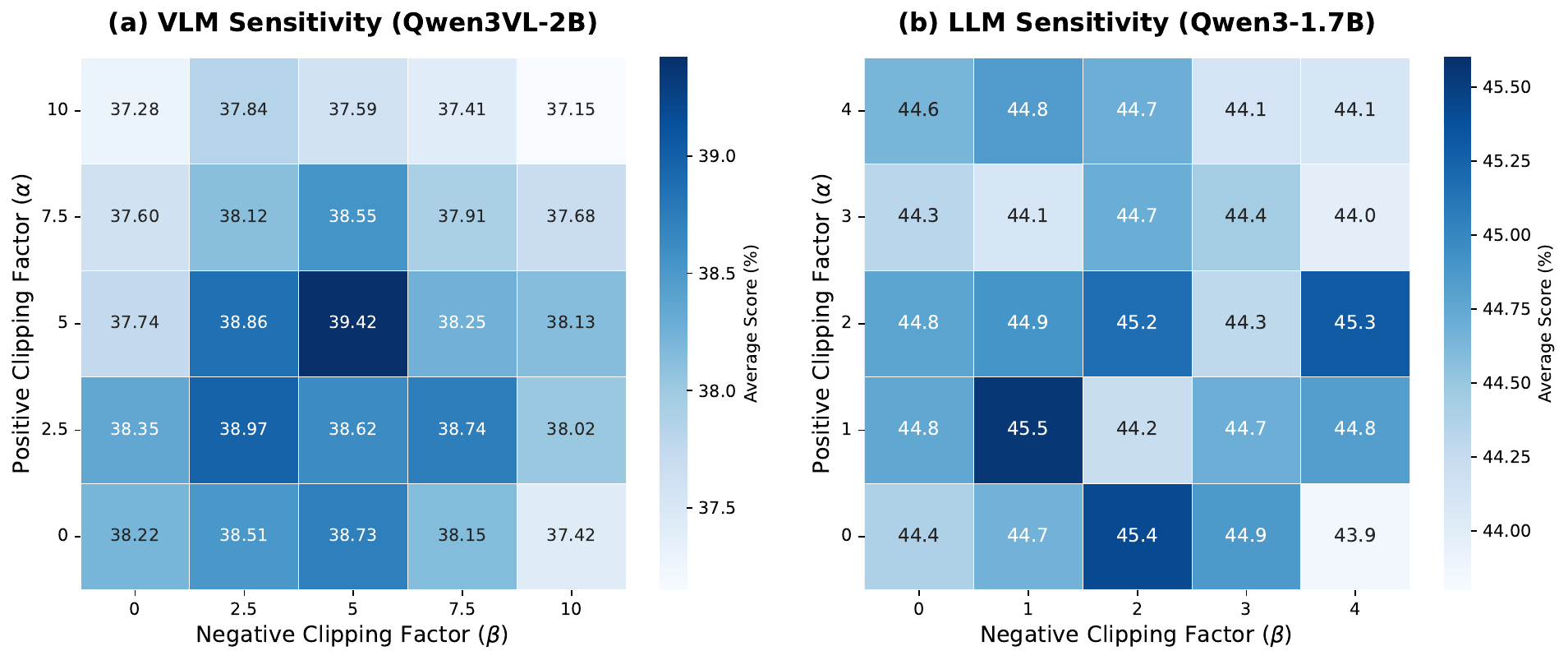}
    \caption{\textbf{The optimal clipping sensitivity is 
modality-dependent.}
Heatmaps of average accuracy (\%) under different 
positive and negative clipping sensitivity factors 
$\alpha$ and $\beta$.}
    \label{fig:sensitivity_heatmap}
    \vspace{-1em}
  \end{minipage}
\end{figure*}

\noindent \textbf{Clipping Fraction and Gradient Efficiency.} 
To verify the training efficiency and optimization dynamics of VA-SPO, we evaluate its behavior alongside several baseline algorithms. 
As illustrated in Figure~\ref{fig:clipping_fraction} (right), these methods exhibit different behaviors governed by their respective boundary designs. 
Specifically, GRPO (with no inherent policy clipping) and DAPO (relying on wide static bounds of $[0.80, 1.28]$) ingest nearly all gradient updates, resulting in negligible clipping fractions ($<0.5\%$). 
Conversely, GSPO imposes a tight symmetric constraint ($[0.9997, 1.0004]$), discarding a large portion ($\sim 24.6\%$ to $28.6\%$) of the data without semantic distinction. 
In contrast, VA-SPO consistently yields the highest average clipping fraction across both scales, capping $30.51\%$ of gradients on the 2B model and $34.99\%$ on the 8B model.

Intuitively, discarding a substantial fraction of samples during gradient estimation might seem detrimental to data efficiency. 
However, the synchronous training reward trajectories in Figure~\ref{fig:clipping_fraction} (left) provide a counter-intuitive insight: despite clipping over $30\%$ of the updates, VA-SPO's training reward steadily scales and achieves competitive or superior performance. 
This higher gradient efficiency is primarily attributed to the proposed \textbf{variance-aware dynamic clipping} mechanism. 
In complex visual reasoning, severe visual hallucinations (i.e., highly negative advantages) tend to trigger excessive policy variance. 
While GRPO and DAPO ingest this optimization noise and GSPO clips without distinction, VA-SPO dynamically shrinks the lower bound as policy divergence escalates. 
Consequently, the discarded gradients are not random samples, but targeted, low-quality hallucination noise. 
By ensuring that the remaining updates are cleaner and more reliable, VA-SPO yields a more robust convergence path and an elevated performance ceiling. 
Furthermore, the increasing clipping fraction from 2B to 8B empirically validates that larger VLMs exhibit more intricate hallucination behaviors, making variance-aware compression essential for maintaining stable optimization at scale.

\subsection{Ablation Studies}

\subsubsection{Role of Dynamic Clipping.} 
To rigorously evaluate the efficacy of our dynamic variance-aware clipping, we first establish a clear experimental baseline. Following the strong GSPO setting, our static boundaries are strictly constrained to a lower limit of $1-0.0003$ and an upper limit of $1+0.0004$. Against this static backdrop, we dissect the individual contributions of our two dynamic components in Table \ref{tab:ablation_comp}. For the hybrid variants, we activate the dynamic equation for one bound while freezing the other at its static GSPO value.

Conceptually, the \textbf{Dynamic Positive Expansion} dynamically expands the upper bound during high-variance states to \textit{amplify exploration}. Enabling this component alone (dynamic upper bound combined with a static lower bound of $1-0.0003$) allows the model to capture rare correct reasoning paths, boosting scores on challenging benchmarks like MathVision. However, without restricting high-variance negative samples, it introduces severe training noise. Conversely, the \textbf{Dynamic Negative Compression} dynamically shrinks the lower bound to \textit{reduce noise}. Enabling only this compression mechanism (dynamic lower bound combined with a static upper bound of $1+0.0004$) robustly filters out visual hallucinations. Yet, without extra exploration space for positive samples, the ultimate performance ceiling remains bottlenecked. Combining both mechanisms achieves the optimal synergy, successfully unlocking the highest average reasoning accuracy by aggressively exploring high-value logic while penalizing hallucination noise.

\begin{table*}[t]
\centering
\caption{\textbf{Policy-ratio-based adaptation achieves 
higher average accuracy on Qwen3-VL-2B, substantially 
outperforming reward-based adaptation.} Reward-based adaptation uses group-level reward statistics, while policy-ratio-based adaptation uses within-group policy ratio dispersion.}
\label{tab:ablation_signal_type}
\begin{tabular*}{\textwidth}{@{\extracolsep{\fill}}l | cccccc | c@{}}
\toprule
\textbf{Clipping Signal} & \textbf{DynaMath} & \textbf{LogicVista} & \textbf{WeMath} & \textbf{\begin{tabular}[c]{@{}c@{}}MathVerse\\ (Mini)\end{tabular}} & \textbf{MathVision} & \textbf{\begin{tabular}[c]{@{}c@{}}MathVista\\ (Mini)\end{tabular}} & \textbf{Avg.} \\
\midrule
Reward-based & 14.17 & 39.37 & 40.19 & 44.80 & \textbf{18.59} & 56.20 & 35.55 \\
\textbf{Policy-ratio-based} & \textbf{20.36} & \textbf{43.40} & \textbf{43.14} & \textbf{48.73} & 18.42 & \textbf{61.50} & \textbf{39.26} \\
\bottomrule
\end{tabular*}
\end{table*}

\begin{table*}[t]
    \centering
    \caption{\textbf{VA-SPO achieves the highest average 
accuracy on Qwen3-1.7B and Qwen3-8B across five text reasoning benchmarks.} The best result in each 
benchmark column for each model scale is highlighted 
in bold.}
    \label{tab:language-main-result}
    \begin{tabular*}{\textwidth}{@{\extracolsep{\fill}}l | l | ccccc | c@{}}
            \toprule
            \textbf{Model} & \textbf{Method} & \textbf{AMC2023} & \textbf{AIME2024} & \textbf{AIME2025} & \textbf{Minerva} & \textbf{Olympiad} & \textbf{Avg.} \\
            \midrule
            \multirow{5}{*}{Qwen3-1.7B} 
            & SFT    & 59.5 & 28.5 & 23.5 & 33.7 & 44.6 & 38.0 \\
            & GRPO    & 60.4 & 32.5 & 27.7 & 33.4 & 46.8 & 40.2 \\
            & DAPO    & 67.5 & 37.9 & 29.4 & 36.5 & 51.6 & 44.6 \\
            & GSPO    & 68.0 & 38.3 & 28.8 & 35.4 & 51.5 & 44.4 \\
             & \textbf{VA-SPO} & \textbf{69.7} & \textbf{39.0} & \textbf{30.8} & \textbf{36.0} & \textbf{52.3} & \textbf{45.5} \\
            
            \midrule 
            
            \multirow{5}{*}{Qwen3-8B} 
            & SFT    & 69.0 & 46.3 & 31.7 & 38.1 & 49.4 & 46.9 \\
            & GRPO    & 77.8 & 59.6 & 43.3 & 42.7 & 56.8 & 56.0 \\
            & DAPO    & 82.7   & 62.3   & 49.4   & 42.9   & 60.2   & 59.5  \\
            & GSPO    & 82.6 & 65.2 & 46.9 & 43.5 & 60.2 & 59.7 \\
             & \textbf{VA-SPO} & \textbf{83.0} & \textbf{66.3} & \textbf{49.5} & \textbf{44.0} & \textbf{60.9} & \textbf{60.7} \\
            \bottomrule
        \end{tabular*}
        \vspace{-1em}
\end{table*}

\subsubsection{Exploration of Clipping Signals.} 
A critical design choice in VA-SPO is the selection of the driving signal to regulate the clipping bound. 
We evaluate different clipping signals by comparing an exogenous strategy inspired by AWPO~\citep{awpo}, which utilizes the variance of the reward, against our endogenous strategy that leverages the variance of the internal policy ratio. 

As shown in Table~\ref{tab:ablation_signal_type}, employing the reward variance as the clipping bound yields an average score of 35.55\%. In contrast, guiding the clipping bound via the policy ratio variance lifts the average performance to \textbf{39.42\%}.  These results demonstrate the advantage of internal policy signals over external environment rewards for shaping the clipping bound. While external reward or advantage signals reflect the final task fulfillment quality, they are prone to reward sparsity, high variance, and optimization lag. Conversely, the internal policy ratio captures the instantaneous optimization drift and training stability within the policy space. By employing the policy ratio variance as the clipping bound, VA-SPO provides precise, fine-grained, and responsive regularization, preventing destructive gradient updates and leading to a robust optimization trajectory in reinforcement learning for vision-language models.

\subsubsection{Generalization Across Modalities and Scales.} 
To demonstrate that \textit{VA-SPO} generalizes across modalities and capacities, we further evaluate on text-only LLMs. We train Qwen3-1.7B and 8B on DAPO-Math-17K~\citep{dapo} (learning rate $1e^{-6}$, batch size 128, response length 10{,}240, $\alpha=\beta=1$) and evaluate on five text reasoning benchmarks: AMC2023~\citep{amc2023}, AIME2024, AIME2025~\citep{aime}, Minerva~\citep{minerva}, and Olympiad~\citep{olympiad}. 

As shown in Table~\ref{tab:language-main-result}, VA-SPO outperforms the SFT baselines and all three RL competitors (GRPO, GSPO, and DAPO) across both model scales. 
At the 1.7B scale, VA-SPO reaches \textbf{45.5\%}, surpassing DAPO (44.6\%) and GSPO (44.4\%), and the advantage scales with capacity, boosting the 8B average to \textbf{60.7\%}. These consistent gains demonstrate VA-SPO's generalization beyond the visual modality.

Furthermore, we observe that the optimal scaling factors ($\alpha$ and $\beta$) for our adaptive clipping mechanism exhibit distinct profiles across modalities, naturally shifting from ($\alpha=1, \beta=1$) for LLMs to ($\alpha=5, \beta=5$) for VLMs.
As analyzed in Figure~\ref{fig:group_std}, this discrepancy directly reflects the different variance \emph{intensities} the two modalities exhibit during training. The policy-ratio variance of the VLM is both larger in magnitude and spikier than that of the LLM, because visual inputs inject substantially more optimization variance than pure text tokens. A larger $\sigma_r$ scale means the same static bound would be perturbed far more strongly, so VLM training requires proportionally larger sensitivity multipliers ($\alpha=\beta=5$) to translate this wider divergence range into a usable dynamic bound, whereas the LLM's tighter divergence is already well-served by ($\alpha=\beta=1$).
We emphasize that although the two multipliers coincide at the optimum, the mechanism stays fundamentally asymmetric: for any $\sigma_r>0$ the bounds $\epsilon_{pos}$ and $\epsilon_{neg}$ still diverge, so equal sensitivities do not imply a symmetric trust region. The multipliers set \emph{how fast} each side reacts, and the finding that both should react at the same rate is itself an empirical result, not a built-in constraint.
This phenomenon justifies our core design of employing endogenous policy-ratio variance, as it naturally senses and accommodates the unique training properties and variance tolerances across different modalities.

\subsubsection{Sensitivity Analysis of Scaling Factors.} 
The heatmaps in Figure~\ref{fig:sensitivity_heatmap} corroborate this: both share a unimodal structure along the diagonal $\alpha=\beta$, and skewed settings such as $\alpha=10,\beta=5$ uniformly degrade performance. The optimum is modality-specific---the VLM peaks at $(\alpha=5,\beta=5)$ and the LLM at the tighter $(\alpha=1,\beta=1)$---directly reflecting the larger policy-ratio variance that visual inputs inject relative to pure text.

\section{Conclusion}

We identified the \textit{Static Dilemma} in visual reasoning and proposed \textbf{Variance-Aware Sequence Policy Optimization (VA-SPO)}, which modulates the trust region using the model's real-time policy-ratio variance. Across challenging multimodal reasoning benchmarks, VA-SPO consistently improves over the symmetric GSPO baseline, and the advantage both scales with model capacity and transfers to text-only reasoning. These results indicate that dynamic asymmetric clipping preserves exploratory logic on hard prompts while suppressing noisy updates on easy ones, a practical direction for multimodal reinforcement learning.

\bibliography{main}

\end{document}